\documentclass[letterpaper]{article} 
\usepackage{aaai2027}  
\usepackage[hyphens]{url}  
\usepackage{graphicx} 
\usepackage{natbib}  
\usepackage{caption} 
\usepackage{amsmath}
\usepackage{amssymb}
\usepackage{booktabs}
\usepackage{multirow}
\usepackage{colortbl}

\newcommand{\venue}[1]{\textit{#1}}
\title{CMM-Adapter: Cross-Modal Mixture of Adapters for RGB-X Semantic Segmentation}

\author {
    Jinpeng Chen\textsuperscript{\rm 1}\equalcontrib,
    Lingfeng Wang\textsuperscript{\rm 1}\equalcontrib,
    Weiqing Min\textsuperscript{\rm 2,3},
    Yaohui Zhu\textsuperscript{\rm 1}\corresponding,
    Shuqiang Jiang\textsuperscript{\rm 2,3}
}
\affiliations {
    \textsuperscript{\rm 1}College of Information Science and Technology, Beijing University of Chemical Technology\\
    \textsuperscript{\rm 2}State Key Laboratory of AI Safety, Institute of Computing Technology, Chinese Academy of Sciences\\
    \textsuperscript{\rm 3}University of Chinese Academy of Sciences\\
    
    \{jinpengchen, lfwang, yaohui.zhu\}@buct.edu.cn, \{minweiqing, sqjiang\}@ict.ac.cn
}

\begin{document}

\maketitle

\begin{abstract}

RGB-X semantic segmentation addresses the limitation of RGB-only methods under adverse conditions by incorporating complementary modalities.
Adapter-based methods emerge as a compelling solution to RGB-X semantic segmentation.
However, existing cross-modal interactive adapters, constrained by fixed interaction strategies, struggle to adaptively capture complementary features across modalities.
In this paper, we propose Cross-Modal Mixture of Adapters (CMM-Adapter), a parameter-efficient adaptation framework for RGB-X segmentation. Inspired by Mixture of Experts, CMM-Adapter maintains a pool of lightweight adapters and employs modality-specific routing mechanisms that adaptively select experts to enable bidirectional cross-modal enhancement. Furthermore, recognizing that the relative advantages of different modalities vary spatially, we introduce a local routing network that performs region-specific expert selection, enabling fine-grained fusion with local dependencies.
CMM-Adapter achieves state-of-the-art or competitive performance on a wide range of multimodal semantic segmentation datasets.
Our code is available at
\url{https://github.com/buctz/CMM-Adapter}.
\end{abstract}

\section{Introduction}
\label{sec.intro}

Semantic segmentation is a fundamental technique for scene understanding in autonomous driving \cite{wang_cross-dataset_2022, kim_weakly_2024}, intelligent surveillance \cite{abdullah_semantic_2023, ma_semantic_2024}, and robot navigation \cite{yu_study_2023}. 
In contrast to single-modality RGB segmentation, RGB-X semantic segmentation introduces an auxiliary modality X (e.g., thermal, depth, and event) alongside RGB, enabling the model to leverage complementary cues for more robust pixel-level prediction.
RGB-X semantic segmentation is a typical multimodal task that has substantially less annotated training data than single-modal RGB segmentation. Recently, pretrained foundation models provide strong transferable visual representations, making parameter-efficient fine-tuning particularly suitable for downstream task adaptation, especially in scenarios with scarce training data. Parameter-efficient fine-tuning introduces only a small number of trainable parameters while freezing most of the pretrained weights, with representative approaches including prompt tuning \cite{lester_power_2021} and adapter tuning \cite{houlsby_parameter-efficient_2019}. Adapter-based approaches are particularly suited to multimodal tasks because they can assign distinct parameters to different modalities to capture modality-specific characteristics. 
Consequently, adapter-based methods constitute a natural and effective solution for RGB-X semantic segmentation.

\begin{figure}[t]
  \centering
  \includegraphics[width=0.95\columnwidth]{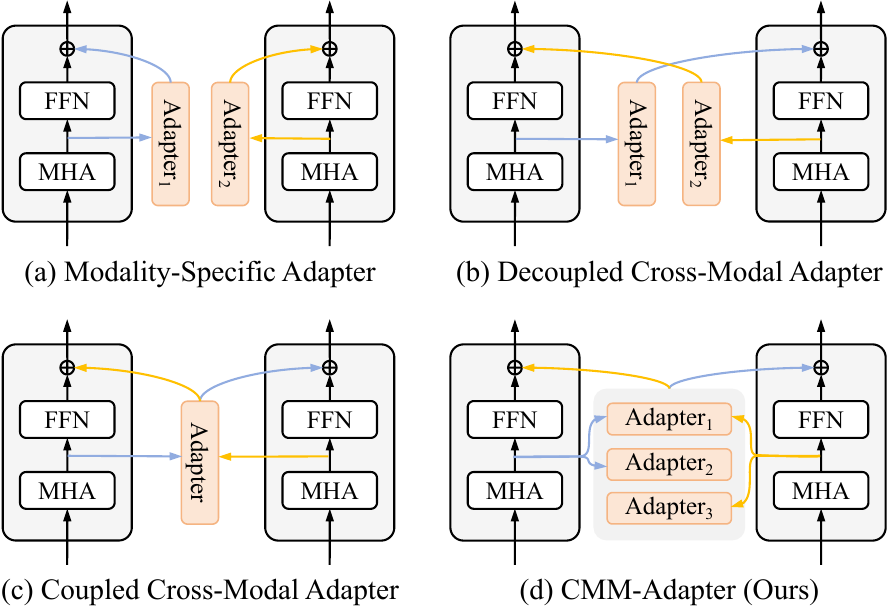}
  \caption{(a) Modality-specific adapter employs separate adapters for each modality. (b) Decoupled cross-modal adapter employs separate adapters for modality interactions. (c) Coupled cross-modal adapter employs shared adapters for modality interactions. (d) Our method dynamically selects adapters for modality interactions.}
  \label{fig.intro.adapters}
\end{figure}

Existing multimodal adaptation methods can be categorized into modality-specific and cross-modal interactive types, as shown in Figure~\ref{fig.intro.adapters}. Modality-specific methods \cite{yang_mma_2024} 
adapt each modality separately with independent adapters. Such methods are suitable when the feature spaces of different modalities are substantially different. However, in RGB-X semantic segmentation, two images are almost spatially aligned with shared scene semantics. Treating them in isolation makes it difficult to fully exploit their complementarity. Cross-modal interactive adaptation is generally divided into decoupled \cite{wang_multi-modal_2025} and coupled \cite{cao_bi-directional_2024} paradigms. 
The former tends to extract modality-specific discrepant features, while neglecting common features shared across modalities; the latter prioritizes cross-modal common feature extraction but overlooks modality-specific discrepant cues. 
Both paradigms rely on fixed interaction mechanisms, which inherently preclude the adaptive capture of complementary information across modalities.

\begin{figure}[t]
  \centering
  \includegraphics[width=0.95\columnwidth]{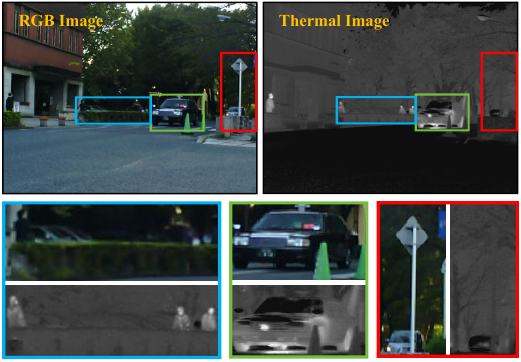}
  \caption{
  The advantages between RGB and thermal image vary across regions.
  Blue box: thermal image provides clearer human outlines than RGB image. 
  Green box: RGB image offers richer texture information, whereas thermal image shows stronger edge information.
  Red box: RGB image demonstrates superior texture details than thermal image.
  }
  \label{fig.intro.local}
\end{figure}

In this paper, we propose \textbf{C}ross-\textbf{M}odal \textbf{M}ixture of \textbf{Adapter}s (CMM-Adapter), a parameter-efficient adaptation method for RGB-X segmentation. 
Inspired by Mixture of Experts \cite{jacobs_adaptive_1991}, CMM-Adapter assembles numerous lightweight adapters into an expert pool, 
providing comprehensive pattern learners to capture the distinct characteristics of each modality.
Meanwhile, it establishes modality-specific routing mechanisms that adaptively select adapters from this pool to enable bidirectional cross-modal enhancement, thereby preserving modality-dependent adaptation.
Moreover, the advantages offered by the two modalities are spatially heterogeneous, as demonstrated in Figure~\ref{fig.intro.local}.
For example, the RGB image provides richer texture details in the red box, while the thermal image excels in depicting human body outlines in the blue box.
To move beyond a uniform routing policy across the entire image, we introduce a local routing network that permits region-specific expert selection, thus facilitating fine-grained cross-modal fusion with local dependencies.
By integrating the CMM-Adapter into Mask2Former \cite{cheng_masked-attention_2022}, we obtain efficient RGB-X segmentation with only a few additional trainable parameters.

In summary, our contributions are as follows:
\begin{itemize}

  \item We propose CMM-Adapter, a parameter-efficient method that uses modality-specific routers to select adapters, adaptively capturing complementary information across modalities.

  \item  We introduce a local routing network that performs spatially heterogeneous expert selection, moving beyond image-level uniform routing to enable fine-grained cross-modal fusion with local dependencies.

  \item We integrate the CMM-Adapter into Mask2Former and extensive experimental results demonstrate the effectiveness of our method on a wide range of multimodal semantic segmentation datasets.
  
\end{itemize}

\section{Related Work}
\label{sec.rel}

\subsection{RGB-X Semantic Segmentation}
Early RGB-X semantic segmentation methods mainly focus on designing fusion modules for specific modality pairs. For RGB-T and RGB-D settings, representative works investigate multi-scale fusion \cite{zhou_mffenet_2022, lin_cascaded_2017, lin_zig-zag_2020}, bidirectional cross-modal interaction \cite{wu_complementarity-aware_2022, lv_context-aware_2024, chen_bi-directional_2020}, and discrepancy-aware alignment \cite{zhang_abmdrnet_2021, zhao_mitigating_2024}. 
Moreover, pair-specific methods \cite{liu_sharecmp_2025} further exploit polarization-aware feature sharing for RGB-P and depth-derived geometry \cite{yin_dformerv2_2025} priors for RGB-D.
Recent studies \cite{zhang_cmx_2023, zhang_delivering_2023} have shifted toward unified semantic segmentation that can accommodate RGB inputs together with any other single modality or any multimodal combination. 
More recently, several works have employed efficient adaptation techniques to address these tasks by leveraging dual prompts \cite{dong_efficient_2024} and multi-directional adapters \cite{li_stitchfusion_2025}.
In contrast, we present a parameter-efficient cross-modal adapter built upon a mixture-of-experts mechanism, which substantially reduces trainable parameters while maintaining strong adaptation capability.

\begin{figure*}[t]
  \centering
  \includegraphics[width=0.95\textwidth]{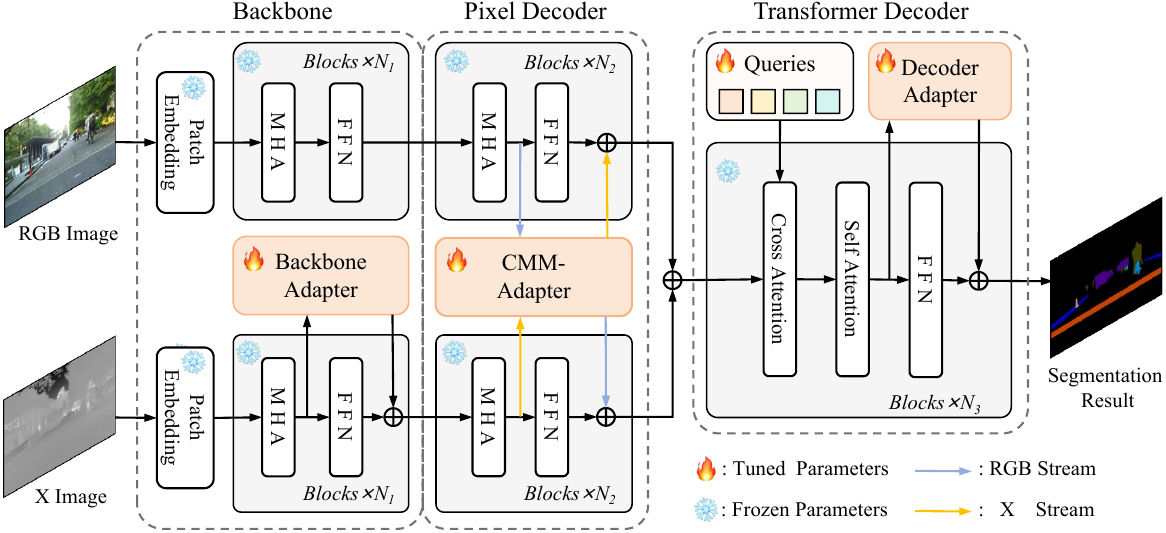}
\caption{The overall framework is built on Mask2Former~\cite{cheng_masked-attention_2022}. First, a shared frozen backbone extracts RGB and X features, with a backbone adapter activated for the X stream. Next, the CMM-Adapter performs bidirectional cross-modal enhancement in the dual-stream pixel decoder. Finally, a decoder adapter transforms queries to produce segmentation outputs.}
  \label{fig.arch}
\end{figure*}

\subsection{Parameter-Efficient Fine-Tuning}
Parameter-efficient fine-tuning (PEFT) adapts pretrained models by optimizing only a small set of additional parameters. In natural language processing, adapter, prompt, and prefix tuning \cite{houlsby_parameter-efficient_2019, lester_power_2021, li_prefix-tuning_2021} establish the core PEFT paradigm. This paradigm has been extended to vision transformers via visual prompts and lightweight adapters \cite{chen_adaptformer_2022, jia_visual_2022, dong_efficient_2023}. LoRA \cite{hu_lora_2022} further improves efficiency by introducing low-rank updates to pretrained weights.
In multimodal tracking and classification, adapter-based methods \cite{cao_bi-directional_2024, yang_mma_2024} demonstrate the potential of PEFT, but their cross-modal adaptation is typically configured as either weakly coupled independent branches or a single shared transformation. The former under-utilizes complementary information, while the latter cannot adapt its transformation to modality-dependent characteristics. In contrast, CMM-Adapter organizes lightweight adapters as a shared expert pool and performs modality-specific expert routing for parameter-efficient cross-modal interaction.

\subsection{Mixture of Experts}
Mixture of Experts (MoE) \cite{jacobs_adaptive_1991} introduces conditional computation by activating only a subset of experts for each input. Prior studies show that sparse top-$k$ routing can substantially improve capacity-efficiency trade-offs \cite{shazeer_outrageously_2017, fedus_switch_2022}. Motivated by this property, recent PEFT works apply MoE-style adapter designs to increase specialization and transferability. Such designs have been explored in different tasks, including 2D and 3D classification \cite{li_adapter-x_2026}, continual learning for vision-language models \cite{yu_boosting_2024}, and multimodal sarcasm detection \cite{xie_moba_2024}.
However, existing routing strategies are often either globally pooled or token-wise. Global routing ignores local differences, while token-level routing is typically noisy and expensive for dense prediction. 
In contrast, our CMM-Adapter adopts a local routing strategy to enable spatially varying cross-modal adaptation.

\section{Method}
\label{sec.method}

This work investigates an adapter-based paradigm for RGB-X semantic segmentation. 
We propose the CMM-Adapter method to adaptively capture complementary features across modalities.
Before introducing the CMM-Adapter in detail, we first describe the overall framework.

\subsection{Overall Architecture}
Figure~\ref{fig.arch} illustrates our framework, which is built upon Mask2Former~\cite{cheng_masked-attention_2022}. 
It is adapted to take a spatially aligned RGB-X image pair as input and predicts a semantic label map.
The RGB image and the auxiliary X image are first embedded into two feature streams and processed by a shared backbone. Since the backbone is pretrained on RGB data, a backbone adapter is inserted only into the X stream to reduce the modality gap while keeping the two streams in a shared representation space.
The backbone outputs are then passed to two modality-specific pixel decoders. In each pixel-decoder layer, 
the CMM-Adapter then performs bidirectional cross-modal enhancement by exchanging complementary residual information between the RGB and X streams.

After the final pixel-decoder layer, the two streams produce multi-scale pixel features and mask features. The features of the two modalities are fused and sent to the transformer decoder, where learnable queries are iteratively refined. 
Decoder adapters further adapt the query representations.
Finally, the refined queries and the fused mask features are combined to produce a semantic label map.

\begin{figure*}[t]
\centering
\includegraphics[width=0.95\textwidth]{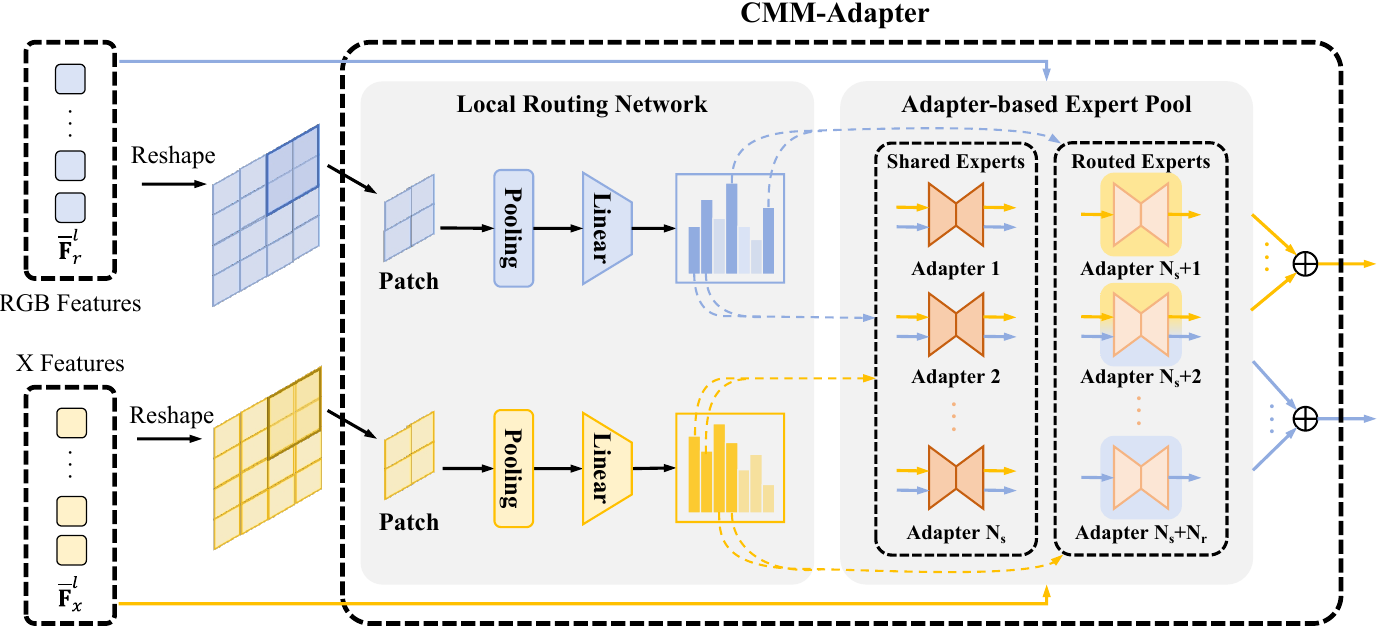}
\caption{Pipeline of our CMM-Adapter. First, 
the features of both modalities are reshaped into 2D feature maps. Then, for each local patch, the corresponding features are fed into a local routing network to dynamically select experts from an adapter-based expert pool. 
Finally, the selected experts are aggregated with learned weights to enhance the other modality.
}
\label{fig.cmm-adapter}
\end{figure*}

\subsection{Cross-modal Mixture of Adapters}
Figure~\ref{fig.cmm-adapter} illustrates the detailed structure of the CMM-Adapter, which consists of two key components: modality-specific local routing networks and adapter-based expert pool. Let $m\in\{r,x\}$ denote the RGB or X modality, and $l$ be the layer index of the pixel decoder.
For a given feature  $\mathbf{F}^{l-1}_{m}$, the pixel-decoder $\mathcal{D}^{l}_{m}(\cdot)$ produces the features as follows:
\begin{equation}
\widetilde{\mathbf{F}}^{l}_{m}, 
\overline{\mathbf{F}}^{l}_{m} =\mathcal{D}^{l}_{m}(\mathbf{F}^{l-1}_{m}),
\label{eq:pixel-decoder-pre-adapt}
\end{equation}
where $\widetilde{\mathbf{F}}^{l}_{m}$ denotes the final output features and $\overline{\mathbf{F}}^{l}_{m}$ corresponds to the intermediate features obtained before the feed-forward network (FFN) layer.
The CMM-Adapter enhances cross-modal representations through residual connections. Two modality-specific CMM-Adapters are employed to generate complementary information from the opposite modality.
This process is formalized as follows:
\begin{equation}
\left\{
\begin{aligned}
\mathbf{F}^{l}_{r} &= \widetilde{\mathbf{F}}^{l}_{r}
+ \operatorname{CMMA}^{l}_{x}(\overline{\mathbf{F}}^{l}_{x}) \\
\mathbf{F}^{l}_{x} &= \widetilde{\mathbf{F}}^{l}_{x}
+ \operatorname{CMMA}^{l}_{r}(\overline{\mathbf{F}}^{l}_{r})
\end{aligned}
\right.,
\label{eq:cross-modal-adapting}
\end{equation}
where $\operatorname{CMMA}^{l}_{x}(\cdot)$ and $\operatorname{CMMA}^{l}_{r}(\cdot)$ are the CMM-Adapter associated with X and RGB modality at the 
$l$-th layer, respectively. 
$\mathbf{F}^{l}_{r}$ and $\mathbf{F}^{l}_{x}$ 
represent the corresponding enhanced RGB and X features, respectively.
Inspired by the MoE architecture used in DeepSeek-V2~\cite{liu_deepseek-v2_2024},
our CMM-Adapter is defined as follows:
\begin{equation}
\operatorname{CMMA}^{l}_{m}(\overline{\mathbf{F}}^{l}_{m})
 = \sum_{i=1}^{N_s+N_r} \mathcal{G}^{l}_{m}(\overline{\mathbf{F}}^{l}_{m})_{i} \odot \mathcal{E}^{l}_{i}(\overline{\mathbf{F}}^{l}_{m}),
\label{eq:cmma-aggregation}
\end{equation}
where $\mathcal{G}^{l}_{m}(\cdot)$ are local routing networks that predict the spatial weight map for expert selection, $\mathcal{E}^{l}_{i}(\cdot)$ denotes the $i$-th adapter in the expert pool at the $l$-th layer. $N_r$ and $N_s$ are the number of routed experts and shared experts, respectively. $\odot$ denotes element-wise multiplication with broadcasting over feature channels.

\noindent\textbf{Local Routing Network.}
The advantages between RGB and X modality vary across regions. 
Applying a unified routing strategy to the entire global image is insufficient to capture these regional variations.
In contrast, assigning a distinct route to every token is difficult to optimize and computationally expensive.
To overcome these limitations, we introduce a region-aware local routing mechanism.

The features fed into the local routing network are reshaped to $\overline{\mathbf{F}}^{l}_{m}\in\mathbb{R}^{H\times W\times C}$, with the spatial size $H\times W$ and $C$ channels. We then apply a pooling layer for spatial aggregation, followed by a linear layer, to produce selection scores for each expert. The formulation is as follows:
\begin{equation}
\mathbf{S}^{l}_{m}
=\operatorname{Linear}^{l}_{m}\!\left(
\operatorname{AP}_{p}(\overline{\mathbf{F}}^{l}_{m})
\right),
\label{eq:local-routing-logits}
\end{equation}
where $\operatorname{AP}_p(\cdot)$ is an average pooling layer with a
$p\times p$ kernel and stride $p$. This pooling operation groups every $p\times p$ tokens into a single region.
Subsequently, $\operatorname{Linear}^{l}_{m}(\cdot)$ maps each region to scores for $(N_s+N_r)$ experts.
As a result, $\mathbf{S}^{l}_{m}\in\mathbb{R}^{\frac{H}{p}\times\frac{W}{p}\times (N_s+N_r)}$ consists of $\frac{H}{p}\times\frac{W}{p}$ vectors, each of dimension $(N_s+N_r)$.
In each vector, the first $N_s$ elements correspond to the shared experts, while the remaining $N_r$ elements correspond to the routed experts. Since all shared experts must be activated,
we need to select the top $(K-N_s)$ experts with the highest scores from the routed set, where $K$ denotes the total number of experts to be activated. 
For the selected experts, their scores are normalized using softmax, while setting the scores of the unselected experts to zero. In practice, this operation can be equivalently implemented by assigning a score of $-\infty$ to the unselected experts in $\mathbf{S}^{l}_{m}$, yielding an updated score matrix $\overline{\mathbf{S}}^{l}_{m}$. Then, a softmax is applied  over the entire matrix to obtain the final weight matrix $W^{l}_{m}$, as follows:
\begin{equation}
W^{l}_{m}=\operatorname{SoftMax}(\overline{\mathbf{S}}^{l}_{m}).
\end{equation}
The weight matrix $W^{l}_{m}\in\mathbb{R}^{\frac{H}{p}\times\frac{W}{p}\times (N_s+N_r)}$ is then upsampled via nearest-neighbor interpolation: the weight vector for each patch is replicated $p^2$ times within that patch, thereby matching the original spatial scale $H\times W$.

\noindent\textbf{Adapter-based Expert Pool.}
The expert pool comprises $N_s$ shared experts and $N_r$ routed experts, which offer a diverse set of pattern learners that are capable of capturing the intrinsic characteristics of each modality.
All experts adopt the same adapter architecture.
Inspired by the low-rank adaptation in LoRA~\cite{hu_lora_2022}, each expert introduces a lightweight trainable transformation through down- and up-projection matrices. For an input feature $\mathbf{Z}$, the $i$-th adapter at the $l$-th layer is defined as:
\begin{equation}
\mathcal{E}^{l}_{i}(\mathbf{Z})
=\mathbf{W}^{l,i}_{\mathrm{up}}
\sigma\!\left(\mathbf{W}^{l,i}_{\mathrm{down}}\mathbf{Z}\right),
\label{eq:adapter-expert}
\end{equation}
where $\mathcal{E}^{l}_{i}(\cdot)$ denotes the $i$-th adapter, $\mathbf{W}^{l,i}_{\mathrm{down}}$ and $\mathbf{W}^{l,i}_{\mathrm{up}}$ are its down-projection and up-projection matrices, and $\sigma(\cdot)$ is a nonlinear activation.

\subsection{Backbone and Decoder Adapters}
In addition to the CMM-Adapter, a backbone adapter and a decoder adapter are respectively employed to enhance the adaptability of the backbone and the decoder.

\noindent\textbf{Backbone Adapter.}
Let $\mathbf{H}^{l}_{m}$ denote the output features of modality $m$ at the $l$-th layer of backbone. 
Since the backbone is pretrained on RGB data, the RGB stream directly uses the frozen backbone, while the X stream adds a backbone adapter $\mathrm{BA}^{l}(\cdot)$:
\begin{equation}
\begin{aligned}
\mathbf{H}^{l}_{x} &= \mathcal{B}^{l}(\mathbf{H}^{l-1}_{x})
+\mathrm{BA}^{l}\!\left(\mathcal{B}^{l}(\mathbf{H}^{l-1}_{x})\right),
\end{aligned}
\label{eq:backbone-adapter}
\end{equation}
where $\mathcal{B}^{l}(\cdot)$ denotes the $l$-th layer network of the backbone.
Similar to Eq. \ref{eq:adapter-expert}, $\mathrm{BA}^{l}(\cdot)$ also adopts a low-rank adaptation.

\noindent\textbf{Decoder Adapter.}
After the final pixel-decoder layer, the two streams output multi-scale pixel features $\{\mathbf{P}^{m}_{s}\}_{s=1}^{S}$ and mask features $\mathbf{M}^{m}$, $m\in\{r,x\}$.
The fused features are calculated by $\mathbf{P}_{s}=\mathbf{P}^{r}_{s}+\mathbf{P}^{x}_{s}$ and the fused mask is $\mathbf{M}=\mathbf{M}^{r}+\mathbf{M}^{x}$. 
With the fused multi-scale pixel features, the decoder adapter updates the query representation by:
\begin{equation}
\mathbf{Q}^{l}
=\mathcal{T}^{l}(\mathbf{Q}^{l-1},\mathbf{\{\mathbf{P}_{s}\}_{s=1}^{S}})
+\mathrm{DA}^{l}(\mathbf{Q}^{l-1}),
\label{eq:decoder-adapter}
\end{equation}
where $\mathcal{T}^{l}(\cdot)$ denotes the transformer decoder at the $l$-th layer, and $\mathrm{DA}^{l}(\cdot)$ is the corresponding decoder adapter. 
Similarly, $\mathrm{DA}^{l}(\cdot)$ also adopts a low-rank architecture.
After $T$ decoder layers, the final queries $\mathbf{Q}^{T}$ and the fused mask $\mathbf{M}$ are converted into the semantic prediction:
\begin{equation}
\hat{\mathbf{Y}}=\mathcal{S}(\mathbf{Q}^{T},\mathbf{M}),
\label{eq:semantic-prediction}
\end{equation}
where $\mathcal{S}$ denotes the mask-classification prediction head, and $\hat{\mathbf{Y}}$ is the predicted semantic label map.

\subsection{Training Objective}
Following Mask2Former \cite{cheng_masked-attention_2022}, Hungarian matching assigns query predictions to ground-truth masks according to their classification and mask quality. The matched pairs are supervised by the training objective:
\begin{equation}
\mathcal{L}=\lambda_{\mathrm{cls}}\mathcal{L}_{\mathrm{cls}}
+\lambda_{\mathrm{mask}}\mathcal{L}_{\mathrm{BCE}}
+\lambda_{\mathrm{dice}}\mathcal{L}_{\mathrm{dice}}.
\label{eq:training-objective}
\end{equation}
Here, $\mathcal{L}_{\mathrm{cls}}$ is the classification cross-entropy loss including the no-object class; and $\mathcal{L}_{\mathrm{BCE}}$ and $\mathcal{L}_{\mathrm{dice}}$ are the binary cross-entropy and Dice losses for mask prediction, respectively. Their contributions are controlled by the scalar weights $\lambda_{\mathrm{cls}}$, $\lambda_{\mathrm{mask}}$, and $\lambda_{\mathrm{dice}}$. The same training objective is also applied to intermediate decoder outputs.

\begin{table}[t]
\centering
\begingroup
\small
\setlength{\tabcolsep}{1mm}
\begin{tabular}{l|c|ccc|c}
\toprule
RGB-X & Datasets & Train & Val & Test & Resolution  \\
\midrule
\multirow{2}{*}{RGB-T} 
& MFNet & 784 & 392 & 393 & 640$\times$480 \\
& PST900 & 597 & -- & 288 & 1280$\times$720 \\
\midrule
\multirow{2}{*}{RGB-E} 
& EventScape & 4,077 & -- & 749 & 512$\times$256 \\
& MUSES & 1,500 & 250 & 750 & 1920$\times$1080 \\
\midrule
RGB-L & MUSES & 1,500 & 250 & 750 & 1920$\times$1080 \\
\midrule
RGB-P & ZJU & 344 & -- & 50 & 1224$\times$1024 \\
\bottomrule
\end{tabular}
\endgroup
\caption{Statistics of the RGB-X semantic segmentation datasets used in our experiments.}
\label{tab:multimodal_datasets}
\end{table}

\section{Experiments}
\label{sec.exp}

\begin{table*}[t]
\centering
\begingroup
\small
\setlength{\tabcolsep}{1mm}
\begin{tabular}{@{}ll*{8}{c}@{}}
\toprule
\multirow{2}{*}{Method} & \multirow{2}{*}{Publication} & \multirow{2}{*}{Backbone} & \multirow{2}{*}{\shortstack{Trainable\\Params}} & \multicolumn{2}{c}{RGB-T} & \multicolumn{2}{c}{RGB-E} & RGB-L & RGB-P \\
\cmidrule(lr){5-6} \cmidrule(lr){7-8} \cmidrule(lr){9-9} \cmidrule(lr){10-10}
 & & & & MFNet & PST900 & EventS & MUSES & MUSES & ZJU \\
\midrule
\multicolumn{10}{@{}l}{\textit{Methods with Trainable Backbones}} \\
CAINet~\cite{lv_context-aware_2024} & \venue{TMM'24} & MobileNet-V2 & 12.2M & 58.6 & 84.7 & - & - & - & - \\
RXSSNet~\cite{zhang_novel_2026} & \venue{PR'26} & ConvNeXt-V2 & 98.5M & 61.2 & 87.5 & - & - & - & 93.1 \\
RoadFormer+~\cite{huang_roadformerplus_2025} & \venue{TIV'25} & ConvNeXt-L & 320.3M & 62.7 & - & - & 77.7 & 80.4 & 93.0 \\
\cmidrule[0.1pt](lr){2-10}
CMX~\cite{zhang_cmx_2023} & \venue{TITS'23} & MiT-B4 & 139.9M & 59.7 & - & 64.3 & - & - & 92.6 \\
CMNeXt~\cite{zhang_delivering_2023} & \venue{CVPR'23} & MiT-B2 & 65.1M & 58.4 & - & 62.1 & 70.5 & 72.4 & - \\
GeminiFusion~\cite{jia_geminifusion_2024} & \venue{ICML'24} & MiT-B2 & 42.1M & - & - & - & 68.6 & 74.2 & - \\
ShareCMP~\cite{liu_sharecmp_2025} & \venue{TCSVT'25} & MiT-B4 & 80.5M & 58.3 & - & 62.0 & - & - & 92.7 \\
OmniSegmentor~\cite{yin_omnisegmentor_2025} & \venue{NeurIPS'25} & DFormer-L & 39.0M & 60.6 & - & 65.0 & - & - & - \\
\midrule
\multicolumn{10}{@{}l}{\textit{Parameter-Efficient Fine-Tuning Methods}} \\
PESF-B~\cite{cai_keep_2025} & \venue{CVPR'25} & Swin-L & 16.1M & 59.2 & 88.7 & - & - & - & - \\
StitchFusion~\cite{li_stitchfusion_2025} & \venue{ACM MM'25} & Swin-L & 65.3M & 60.7 & 89.4 & - & - & - & - \\
\rowcolor[rgb]{0.92,0.92,1.00}
\textbf{CMM-Adapter (Ours)} & \venue{AAAI'27} & Swin-L & \textbf{6.4M} & \textbf{62.8} & \textbf{90.2} & \textbf{66.2} & \textbf{77.9} & \textbf{81.2} & \textbf{94.0} \\
\bottomrule
\end{tabular}
\endgroup
\caption{Comparisons of mIoU (\%) across four modality settings. EventS stands for EventScape. ``-'' indicates unavailable or unreported results. On MUSES as with previous methods, performance is evaluated on the validation set.}
\label{tab:overall_results}
\end{table*}

\subsection{Datasets and Setup}
\noindent\textbf{Datasets.} 
To comprehensively evaluate the generalization and robustness of our method, we conduct extensive experiments on four representative multimodal scenarios, encompassing RGB-Thermal (RGB-T), RGB-Event (RGB-E), RGB-LiDAR (RGB-L), and RGB-Polarization (RGB-P).
For RGB-T, MFNet \cite{ha_mfnet_2017} and PST900 \cite{shivakumar_pst900_2020} are adopted for evaluation, providing aligned thermal-RGB pairs under urban driving and subterranean rescue conditions, respectively.
For RGB-E, we use the synthetic EventScape benchmark~\cite{gehrig_combining_2021} and the event subset of MUSES~\cite{brodermann_muses_2024}.
For RGB-L, we use the LiDAR subset of MUSES \cite{brodermann_muses_2024}, which covers diverse weather and lighting conditions.
For RGB-P, the ZJU dataset \cite{xiang_polarization-driven_2021} is chosen, covering diverse scenes with strong reflection and transparency effects.
More details of the datasets can be found in Table~\ref{tab:multimodal_datasets}.

\noindent\textbf{Implementation Details.}
The CMM-Adapter is built on Mask2Former~\cite{cheng_masked-attention_2022} with a Swin Transformer \cite{liu_swin_2021} backbone pre-trained on the COCO dataset.
We group every $4\times 4$ (i.e., $p=4$) tokens into a region, which is fed into the routing network to select the appropriate experts.
The adapter-based expert pool contains $N_s=2$ shared experts and $N_r=10$ routed experts, and each routing decision activates $K=4$ experts in total.

For all experiments, we adopt the AdamW optimizer with a weight decay of 0.01. We use a polynomial learning rate decay schedule with no warm-up, and apply gradient clipping with a threshold of 0.01. During training, we employ several data augmentation strategies, including random resized crop with scales uniformly sampled from $[0.5, 2.0]$, SSD-style color jitter applied to RGB images, and random horizontal flip with a probability of 0.5.
For RGB-T benchmarks, we train the model on MFNet dataset for 20k iterations with a batch size of 4 and an initial learning rate of $1\times10^{-4}$, and on PST900 dataset for 9k iterations with a batch size of 2 and the same initial learning rate. 
On the EventScape dataset, we train for 10k iterations with a batch size of 16 and an initial learning rate of $1\times10^{-3}$. 
For the MUSES dataset under both RGB-E and RGB-L evaluation, we train for 20k iterations with a batch size of 1 and an initial learning rate of $4\times10^{-4}$. 
On ZJU, we train for 20k iterations with a batch size of 2 and an initial learning rate of $1\times10^{-4}$.
All experiments are conducted on NVIDIA RTX 3090 GPUs. Following standard evaluation protocols \cite{zhang_cmx_2023, li_stitchfusion_2025}, we report mean Intersection over Union (mIoU) for fair comparisons across methods.

\subsection{Experimental Results}
Table~\ref{tab:overall_results} presents the performance of comparison methods under the four RGB-X settings.
Among CNN-based methods with trainable backbones, RXSSNet~\cite{zhang_novel_2026} and RoadFormer+~\cite{huang_roadformerplus_2025} are the two best-performing approaches, with RoadFormer+ demonstrating superior performance across multiple datasets. Compared with RoadFormer+, our CMM-Adapter improves mIoU on ZJU by 1.0\%. On MUSES under the RGB-L setting, our method outperforms RoadFormer+ by 0.8\%.
For Transformer-based methods with trainable backbones, CMM-Adapter consistently outperforms all competing approaches, including recent methods 
GeminiFusion~\cite{jia_geminifusion_2024}, ShareCMP~\cite{liu_sharecmp_2025}, and OmniSegmentor~\cite{yin_omnisegmentor_2025}. Specifically, it exceeds the best performance achieved by these methods on MFNet, EventScape, MUSES (RGB-E/RGB-L), and ZJU by 2.2, 1.2, 7.4/7.0, and 1.3 points, respectively, demonstrating advantages over these Transformer-based methods.

Moreover, compared with parameter-efficient fine-tuning methods, our method outperforms StitchFusion~\cite{li_stitchfusion_2025} on MFNet and PST900 by 2.1\% and 0.8\%, respectively, and surpasses PESF-B~\cite{cai_keep_2025} by 3.6\% and 1.5\% on the same datasets. Although PESF-B already requires fewer trainable parameters than StitchFusion, our method further reduces the trainable parameter count from 16.1M to 6.4M. As both PESF-B and our method adopt a Swin-L backbone with approximately 220M total parameters, the ratio of trainable to total parameters drops from 7.3\% to 2.9\%.
These results demonstrate the effectiveness of our method in diverse modalities.

\begin{table}[t]
\centering
\small
\begin{tabular}{lcc}
\toprule
Method 
 & MFNet & PST900 \\
\midrule
All Adapters & 62.8 & 90.2 \\
\textit{Without} Decoder Adapter & 60.5 & 88.7 \\
\textit{Without} Backbone Adapter & 57.8 & 86.8 \\
\textit{Without} CMM-Adapter  & 54.2 & 85.3 \\
\bottomrule
\end{tabular}
\caption{Ablation results for the three adapters on MFNet and PST900 in terms of mIoU (\%).
}
\label{tab:ablation_cmm_adapter}
\end{table}

\begin{table}[t]
\centering
\begingroup
\small
\setlength{\tabcolsep}{1mm}
\begin{tabular}{lcc}
\toprule
Method & MFNet & PST900 \\
\midrule
Decoupled Cross-Modal Adapter & 61.1 & 85.9 \\
Coupled Cross-Modal Adapter & 60.7 & 87.0 \\
\midrule
CMM-Adapter with Global Routing & 60.8 & 87.5 \\
CMM-Adapter with Token Routing & 61.0 & 88.3 \\
\midrule
CMM-Adapter ($p=2$, Ours) & 61.2 & 88.6 \\
CMM-Adapter ($p=4$, Ours) & \textbf{62.8} & \textbf{90.2} \\
CMM-Adapter ($p=6$, Ours) & 62.5 & 90.0 \\
\bottomrule
\end{tabular}
\endgroup
\caption{
Comparison of mIoU (\%) for different adapter variants and routing strategies on MFNet and PST900.
}
\label{tab:ablation_local_routing}
\end{table}

\subsection{Ablation Study}

\noindent\textbf{Effectiveness of Adapters.}
Three adapters, i.e., backbone adapter, decoder adapter, and CMM-Adapter, are used in our work. To validate their effectiveness, we conduct ablation experiments on MFNet and PST900, with results reported in Table~\ref{tab:ablation_cmm_adapter}.
Removing any single adapter consistently leads to a clear performance degradation, confirming that all three components contribute to the overall performance. Notably, the exclusion of the CMM-Adapter incurs the most significant performance drop among the three, highlighting the importance of cross-modal adaptation.

\noindent\textbf{Effectiveness of CMM-Adapter.}
Table~\ref{tab:ablation_local_routing} compares our CMM-Adapter with two standard cross-modal adapter variants (decoupled and coupled), each with a trainable parameter count comparable to that of our method. Both variants consistently underperform our CMM-Adapter by a margin. 
This performance gap strongly validates the critical role of our dynamic routing mechanism in adaptively learning cross-modal features.

Moreover, to validate the effectiveness of our local routing strategy, we compare it against two alternative routing schemes: global routing, which assigns a single route to the entire image, and token routing, which determines a route for each individual token. 
As shown in Table~\ref{tab:ablation_local_routing}, both baselines are consistently outperformed by our method, which achieves the best performance with a region size of 
$p=4$. A finer partition ($p=2$) closely resembles token-level routing and thus becomes more vulnerable to local noise, while a coarser one ($p=6$) tends to aggregate tokens with divergent semantic or modality characteristics, leading to suboptimal routing decisions.

\begin{figure}[t]
  \centering
  \includegraphics[width=0.98\columnwidth]{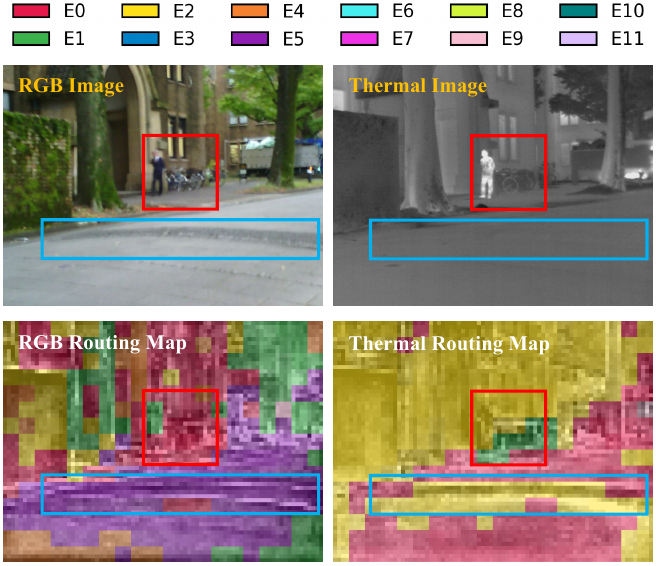}
  \caption{Visualization of local routing on an RGB-thermal image pair with $p=4$.
  E0--E1 denote 2 shared experts and E2--E11 denote 10 routed experts. In the routing map, each region is assigned the color of the expert that has the highest selection probability.
  }
  \label{fig.exp.routing}
\end{figure}

\begin{figure}[t]
  \centering
  \includegraphics[width=0.98\columnwidth]{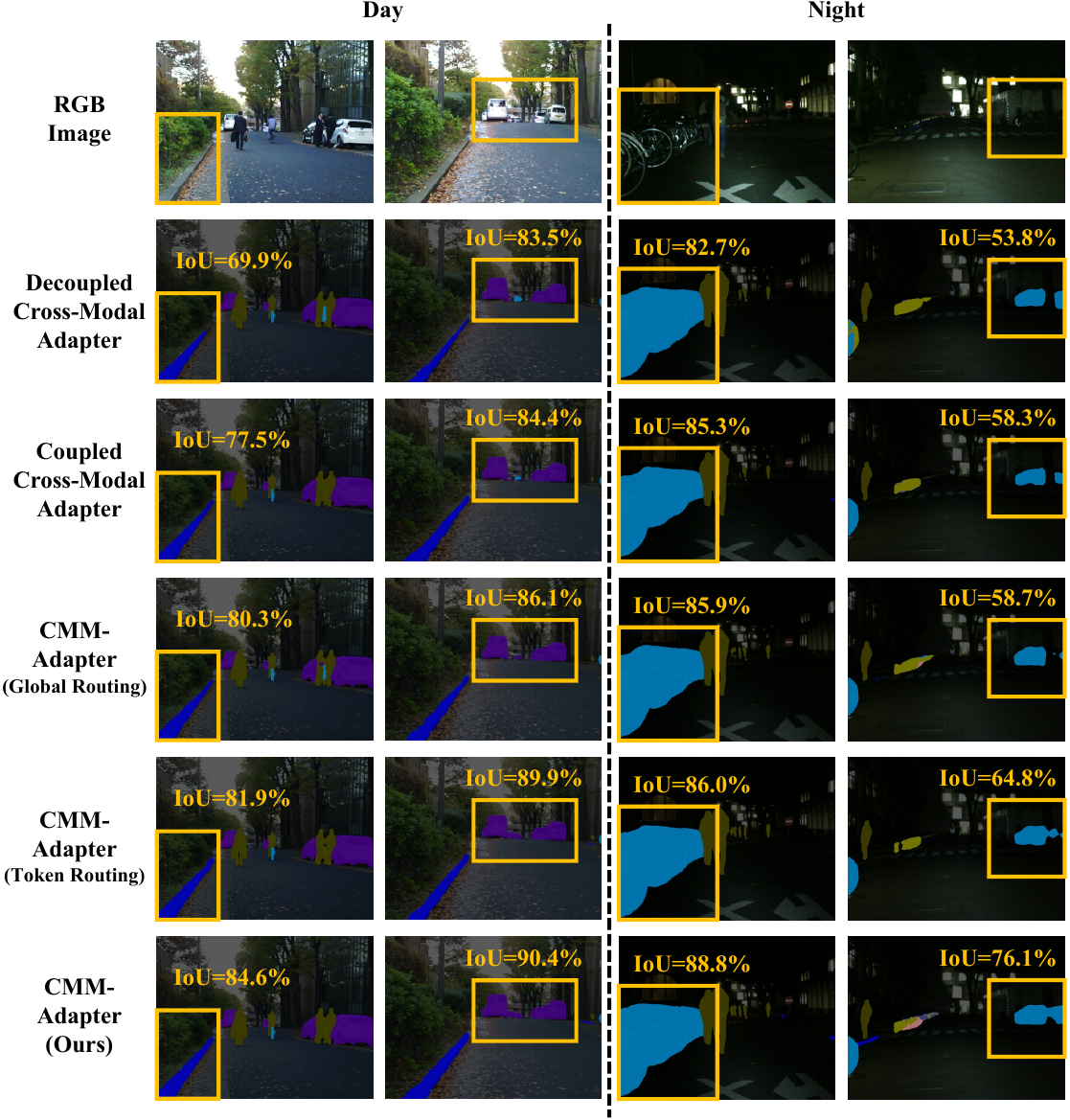}
  \caption{Qualitative comparisons among various methods on the MFNet dataset.
  }
  \label{fig.exp.qualitative}
\end{figure}

\subsection{Further Analysis}

\noindent\textbf{Visualization of Local Routing.}
We visualize the experts selected by the local routing network for each region, as shown in Figure~\ref{fig.exp.routing}. We can observe: (i) For spatially corresponding areas across modalities, experts chosen by the two modalities are largely distinct. In the areas marked by the red or blue boxes, the selected experts differ substantially between the two modalities. (ii) Within the same modality, different spatial areas also exhibit pronounced variations in their selected experts. The experts chosen in the red-boxed areas differ entirely from those in the blue-boxed areas.
These differences between modalities and between regions among experts indicate, to some extent, that our local routing can adaptively select experts based on modality-specific features.

\noindent\textbf{Visualization of Results.}
Figure~\ref{fig.exp.qualitative} presents qualitative comparisons among five methods on the MFNet dataset. 
The comparison methods include a decoupled cross-modal adapter, a coupled cross-modal adapter, CMM-Adapter with global routing, and CMM-Adapter with token routing.
In the two daytime examples, our method achieves the best results in segmenting both curves and cars. For car segmentation, the two cross-modal adapters produce labeling errors, whereas all three CMM-Adapter variants are free from such errors, which demonstrates the advantage of adaptive routing in expert selection. In the two nighttime examples, our method also exhibits superior performance in segmenting multiple bikes. However, the advantage diminishes for larger bike regions. Conversely, for smaller bike regions, our method significantly surpasses the others, indicating its capacity to capture subtle differences. Nevertheless, it is worth noting that overly fine-grained token routing may introduce noise and adversely affect performance, suggesting a trade-off between granularity and robustness.

\FloatBarrier
\section{Conclusion}
In this work, we propose the CMM-Adapter, a parameter-efficient adaptation method for RGB-X semantic segmentation. 
CMM-Adapter maintains a pool of lightweight adapter experts and introduces modality-specific routing mechanisms that dynamically select experts to enable bidirectional cross-modal enhancement. Moreover, recognizing that the relative strengths of different modalities vary across spatial locations, we devise a local routing network that performs region-aware expert selection, thereby achieving fine-grained fusion with preserved local dependencies. Integrated into Mask2Former, CMM-Adapter attains state-of-the-art or competitive performance on a variety of multimodal semantic segmentation datasets, while adding only a few extra trainable parameters.

\section*{Acknowledgments}
This research was supported by National Natural Science Foundation of China (Grant No. 62376017, No. 62676023), the Beijing Natural Science Foundation (Grant No. L253019) and the Fundamental Research Funds for the Central Universities (buctrc202221).

\bibliography{aaai2027}

@article{abdullah_semantic_2023,
  author  = {Abdullah, Faisal and Jalal, Ahmad},
  title   = {Semantic segmentation based crowd tracking and anomaly detection via neuro-fuzzy classifier in smart surveillance system},
  journal = {Arabian Journal for Science and Engineering},
  year    = {2023},
  volume  = {48},
  number  = {2},
  pages   = {2173--2190},
}

@inproceedings{brodermann_muses_2024,
  author    = {Br{\"o}dermann, Tim and Bruggemann, David and Sakaridis, Christos and Ta, Kevin and Liagouris, Odysseas and Corkill, Jason and Van Gool, Luc},
  title     = {{MUSES}: the multi-sensor semantic perception dataset for driving under uncertainty},
  booktitle = {European Conference on Computer Vision},
  year      = {2024},
  pages     = {21--38},
  doi       = {10.1007/978-3-031-73202-7_2},
}

@inproceedings{cai_keep_2025,
  author    = {Cai, Jiaxin and Su, Jingze and Li, Qi and Yang, Wenjie and Wang, Shu and Zhao, Tiesong and He, Shengfeng and Liu, Wenxi},
  title     = {Keep the balance: a parameter-efficient symmetrical framework for {RGB+X} semantic segmentation},
  booktitle = {Proceedings of the IEEE/CVF Conference on Computer Vision and Pattern Recognition},
  year      = {2025},
  pages     = {10587--10598},
}

@inproceedings{cao_bi-directional_2024,
  author    = {Cao, Bing and Guo, Junliang and Zhu, Pengfei and Hu, Qinghua},
  title     = {Bi-directional adapter for multimodal tracking},
  booktitle = {Proceedings of the AAAI Conference on Artificial Intelligence},
  year      = {2024},
  volume    = {38},
  pages     = {927--935},
}

@inproceedings{chen_adaptformer_2022,
  author    = {Chen, Shoufa and Ge, Chongjian and Tong, Zhan and Wang, Jiangliu and Song, Yibing and Wang, Jue and Luo, Ping},
  title     = {{AdaptFormer}: adapting vision transformers for scalable visual recognition},
  booktitle = {Advances in Neural Information Processing Systems},
  year      = {2022},
  volume    = {35},
  pages     = {16664--16678},
}

@inproceedings{chen_bi-directional_2020,
  author    = {Chen, Xiaokang and Lin, Kwan-Yee and Wang, Jingbo and Wu, Wayne and Qian, Chen and Li, Hongsheng and Zeng, Gang},
  title     = {Bi-directional cross-modality feature propagation with separation-and-aggregation gate for {RGB-D} semantic segmentation},
  booktitle = {European Conference on Computer Vision},
  year      = {2020},
  pages     = {561--577},
}

@inproceedings{cheng_masked-attention_2022,
  author    = {Cheng, Bowen and Misra, Ishan and Schwing, Alexander G. and Kirillov, Alexander and Girdhar, Rohit},
  title     = {Masked-attention mask transformer for universal image segmentation},
  booktitle = {Proceedings of the IEEE/CVF Conference on Computer Vision and Pattern Recognition},
  year      = {2022},
  pages     = {1290--1299},
}

@inproceedings{dong_efficient_2023,
  author    = {Dong, Wei and Yan, Dawei and Lin, Zhijun and Wang, Peng},
  title     = {Efficient adaptation of large vision transformer via adapter re-composing},
  booktitle = {Advances in Neural Information Processing Systems},
  year      = {2023},
  volume    = {36},
  pages     = {52548--52567},
}

@inproceedings{dong_efficient_2024,
  author    = {Dong, Shaohua and Feng, Yunhe and Yang, Qing and Huang, Yan and Liu, Dongfang and Fan, Heng},
  title     = {Efficient multimodal semantic segmentation via dual-prompt learning},
  booktitle = {IEEE/RSJ International Conference on Intelligent Robots and Systems},
  year      = {2024},
  pages     = {14196--14203},
}

@article{fedus_switch_2022,
  author  = {Fedus, William and Zoph, Barret and Shazeer, Noam},
  title   = {Switch transformers: scaling to trillion parameter models with simple and efficient sparsity},
  journal = {Journal of Machine Learning Research},
  year    = {2022},
  volume  = {23},
  number  = {120},
  pages   = {1--39},
}

@article{gehrig_combining_2021,
  author  = {Gehrig, Daniel and R{\"u}egg, Michelle and Gehrig, Mathias and Hidalgo-Carri{\'o}, Javier and Scaramuzza, Davide},
  title   = {Combining events and frames using recurrent asynchronous multimodal networks for monocular depth prediction},
  journal = {IEEE Robotics and Automation Letters},
  year    = {2021},
  volume  = {6},
  number  = {2},
  pages   = {2822--2829},
}

@inproceedings{ha_mfnet_2017,
  author    = {Ha, Qishen and Watanabe, Kohei and Karasawa, Takumi and Ushiku, Yoshitaka and Harada, Tatsuya},
  title     = {{MFNet}: towards real-time semantic segmentation for autonomous vehicles with multi-spectral scenes},
  booktitle = {IEEE/RSJ International Conference on Intelligent Robots and Systems},
  year      = {2017},
  pages     = {5108--5115},
}

@inproceedings{houlsby_parameter-efficient_2019,
  author    = {Houlsby, Neil and Giurgiu, Andrei and Jastrzebski, Stanislaw and Morrone, Bruna and De Laroussilhe, Quentin and Gesmundo, Andrea and Attariyan, Mona and Gelly, Sylvain},
  title     = {Parameter-efficient transfer learning for {NLP}},
  booktitle = {International Conference on Machine Learning},
  year      = {2019},
  pages     = {2790--2799},
}

@inproceedings{hu_lora_2022,
  author    = {Hu, Edward J. and Shen, Yelong and Wallis, Phillip and Allen-Zhu, Zeyuan and Li, Yuanzhi and Wang, Shean and Wang, Lu and Chen, Weizhu},
  title     = {{LoRA}: low-rank adaptation of large language models},
  booktitle = {International Conference on Learning Representations},
  year      = {2022},
}

@article{huang_roadformerplus_2025,
  author  = {Huang, Jianxin and Li, Jiahang and Jia, Ning and Sun, Yuxiang and Liu, Chengju and Chen, Qijun and Fan, Rui},
  title   = {{RoadFormer+}: delivering {RGB-X} scene parsing through scale-aware information decoupling and advanced heterogeneous feature fusion},
  journal = {IEEE Transactions on Intelligent Vehicles},
  year    = {2025},
  volume  = {10},
  number  = {5},
  pages   = {3156--3165},
}

@article{jacobs_adaptive_1991,
  author  = {Jacobs, Robert A. and Jordan, Michael I. and Nowlan, Steven J. and Hinton, Geoffrey E.},
  title   = {Adaptive mixtures of local experts},
  journal = {Neural Computation},
  year    = {1991},
  volume  = {3},
  number  = {1},
  pages   = {79--87},
}

@inproceedings{jia_geminifusion_2024,
  author    = {Jia, Ding and Guo, Jianyuan and Han, Kai and Wu, Han and Zhang, Chao and Xu, Chang and Chen, Xinghao},
  title     = {{GeminiFusion}: efficient pixel-wise multimodal fusion for vision transformer},
  booktitle = {International Conference on Machine Learning},
  year      = {2024},
  pages     = {21753--21767},
}

@inproceedings{jia_visual_2022,
  author    = {Jia, Menglin and Tang, Luming and Chen, Bor-Chun and Cardie, Claire and Belongie, Serge and Hariharan, Bharath and Lim, Ser-Nam},
  title     = {Visual prompt tuning},
  booktitle = {European Conference on Computer Vision},
  year      = {2022},
  pages     = {709--727},
}

@inproceedings{kim_weakly_2024,
  author    = {Kim, Dongseob and Lee, Seungho and Choe, Junsuk and Shim, Hyunjung},
  title     = {Weakly supervised semantic segmentation for driving scenes},
  booktitle = {Proceedings of the AAAI Conference on Artificial Intelligence},
  year      = {2024},
  volume    = {38},
  pages     = {2741--2749},
}

@inproceedings{lester_power_2021,
  author    = {Lester, Brian and Al-Rfou, Rami and Constant, Noah},
  title     = {The power of scale for parameter-efficient prompt tuning},
  booktitle = {Proceedings of the 2021 Conference on Empirical Methods in Natural Language Processing},
  year      = {2021},
  pages     = {3045--3059},
}

@article{li_adapter-x_2026,
  author  = {Li, Minglei and Ye, Peng and Zhang, Lin and Bai, Bizhe and Chen, Tao},
  title   = {{Adapter-X}: a general parameter-efficient fine-tuning framework for {2D} and {3D} vision},
  journal = {Neurocomputing},
  year    = {2026},
  volume  = {677},
  pages   = {133113},
  doi     = {10.1016/j.neucom.2026.133113},
}

@inproceedings{li_prefix-tuning_2021,
  author    = {Li, Xiang Lisa and Liang, Percy},
  title     = {Prefix-tuning: optimizing continuous prompts for generation},
  booktitle = {Proceedings of the 59th Annual Meeting of the Association for Computational Linguistics and the 11th International Joint Conference on Natural Language Processing (Volume 1: Long Papers)},
  year      = {2021},
  pages     = {4582--4597},
}

@inproceedings{li_stitchfusion_2025,
  author    = {Li, Bingyu and Zhang, Da and Zhao, Zhiyuan and Gao, Junyu and Li, Xuelong},
  title     = {{StitchFusion}: weaving any visual modalities to enhance multimodal semantic segmentation},
  booktitle = {Proceedings of the ACM International Conference on Multimedia},
  year      = {2025},
  pages     = {1308--1317},
}

@inproceedings{lin_cascaded_2017,
  author    = {Lin, Di and Chen, Guangyong and Cohen-Or, Daniel and Heng, Pheng-Ann and Huang, Hui},
  title     = {Cascaded feature network for semantic segmentation of {RGB-D} images},
  booktitle = {Proceedings of the IEEE International Conference on Computer Vision},
  year      = {2017},
  pages     = {1311--1319},
}

@article{lin_zig-zag_2020,
  author  = {Lin, Di and Huang, Hui},
  title   = {Zig-zag network for semantic segmentation of {RGB-D} images},
  journal = {IEEE Transactions on Pattern Analysis and Machine Intelligence},
  year    = {2020},
  volume  = {42},
  number  = {10},
  pages   = {2642--2655},
}

@misc{liu_deepseek-v2_2024,
  author        = {{DeepSeek-AI}},
  title         = {{DeepSeek-V2}: a strong, economical, and efficient mixture-of-experts language model},
  year          = {2024},
  eprint        = {2405.04434},
  archivePrefix = {arXiv},
}

@article{liu_sharecmp_2025,
  author  = {Liu, Zhuoyan and Wang, Bo and Wang, Lizhi and Mao, Chenyu and Li, Ye},
  title   = {{ShareCMP}: polarization-aware {RGB-P} semantic segmentation},
  journal = {IEEE Transactions on Circuits and Systems for Video Technology},
  year    = {2025},
  volume  = {35},
  number  = {10},
  pages   = {10316--10329},
  doi     = {10.1109/TCSVT.2025.3570764},
}

@inproceedings{liu_swin_2021,
  author    = {Liu, Ze and Lin, Yutong and Cao, Yue and Hu, Han and Wei, Yixuan and Zhang, Zheng and Lin, Stephen and Guo, Baining},
  title     = {Swin transformer: hierarchical vision transformer using shifted windows},
  booktitle = {Proceedings of the IEEE/CVF International Conference on Computer Vision},
  year      = {2021},
  pages     = {10012--10022},
}

@article{lv_context-aware_2024,
  author  = {Lv, Ying and Liu, Zhi and Li, Gongyang},
  title   = {Context-aware interaction network for {RGB-T} semantic segmentation},
  journal = {IEEE Transactions on Multimedia},
  year    = {2024},
  volume  = {26},
  pages   = {6348--6360},
}

@inproceedings{ma_semantic_2024,
  author    = {Ma, Wenbo and Xie, Yu and Wang, Congyan and Zheng, Kaipeng and Chen, Mingkai},
  title     = {Semantic segmentation facilitates semantic communication in surveillance video},
  booktitle = {IEEE/CIC International Conference on Communications in China},
  year      = {2024},
  pages     = {1727--1732},
}

@inproceedings{shazeer_outrageously_2017,
  author    = {Shazeer, Noam and Mirhoseini, Azalia and Maziarz, Krzysztof and Davis, Andy and Le, Quoc and Hinton, Geoffrey and Dean, Jeff},
  title     = {Outrageously large neural networks: the sparsely-gated mixture-of-experts layer},
  booktitle = {International Conference on Learning Representations},
  year      = {2017},
}

@inproceedings{shivakumar_pst900_2020,
  author    = {Shivakumar, Shreyas S. and Rodrigues, Neil and Zhou, Alex and Miller, Ian D. and Kumar, Vijay and Taylor, Camillo J.},
  title     = {{PST900}: {RGB}-thermal calibration, dataset and segmentation network},
  booktitle = {IEEE International Conference on Robotics and Automation},
  year      = {2020},
  pages     = {9441--9447},
}

@inproceedings{wang_cross-dataset_2022,
  author    = {Wang, Li and Li, Dong and Liu, Han and Peng, JinZhang and Tian, Lu and Shan, Yi},
  title     = {Cross-dataset collaborative learning for semantic segmentation in autonomous driving},
  booktitle = {Proceedings of the AAAI Conference on Artificial Intelligence},
  year      = {2022},
  volume    = {36},
  pages     = {2487--2494},
  doi       = {10.1609/aaai.v36i3.20149},
}

@article{wang_multi-modal_2025,
  author  = {Wang, He and Xu, Tianyang and Tang, Zhangyong and Wu, Xiao-Jun and Kittler, Josef},
  title   = {Multi-modal adapter for {RGB-T} tracking},
  journal = {Information Fusion},
  year    = {2025},
  volume  = {118},
  pages   = {102940},
}

@article{wu_complementarity-aware_2022,
  author  = {Wu, Wei and Chu, Tao and Liu, Qiong},
  title   = {Complementarity-aware cross-modal feature fusion network for {RGB-T} semantic segmentation},
  journal = {Pattern Recognition},
  year    = {2022},
  volume  = {131},
  pages   = {108881},
}

@article{xiang_polarization-driven_2021,
  author  = {Xiang, Kaite and Yang, Kailun and Wang, Kaiwei},
  title   = {Polarization-driven semantic segmentation via efficient attention-bridged fusion},
  journal = {Optics Express},
  year    = {2021},
  volume  = {29},
  number  = {4},
  pages   = {4802--4820},
}

@inproceedings{xie_moba_2024,
  author    = {Xie, Yifeng and Zhu, Zhihong and Chen, Xin and Chen, Zhanpeng and Huang, Zhiqi},
  title     = {{MoBA}: mixture of bi-directional adapter for multi-modal sarcasm detection},
  booktitle = {Proceedings of the ACM International Conference on Multimedia},
  year      = {2024},
  pages     = {4264--4272},
}

@inproceedings{yang_mma_2024,
  author    = {Yang, Lingxiao and Zhang, Ru-Yuan and Wang, Yanchen and Xie, Xiaohua},
  title     = {{MMA}: multi-modal adapter for vision-language models},
  booktitle = {Proceedings of the IEEE/CVF Conference on Computer Vision and Pattern Recognition},
  year      = {2024},
  pages     = {23826--23837},
}

@inproceedings{yin_dformerv2_2025,
  author    = {Yin, Bo-Wen and Cao, Jiao-Long and Cheng, Ming-Ming and Hou, Qibin},
  title     = {{DFormerv2}: geometry self-attention for {RGBD} semantic segmentation},
  booktitle = {Proceedings of the IEEE/CVF Conference on Computer Vision and Pattern Recognition},
  year      = {2025},
  pages     = {19345--19355},
}

@inproceedings{yin_omnisegmentor_2025,
  author    = {Yin, Bo-Wen and Cao, Jiao-Long and Zhang, Xuying and Chen, Yuming and Cheng, Ming-Ming and Hou, Qibin},
  title     = {{OmniSegmentor}: a flexible multi-modal learning framework for semantic segmentation},
  booktitle = {Advances in Neural Information Processing Systems},
  year      = {2025},
  volume    = {38},
  pages     = {158338--158359},
  doi       = {10.52202/085713-4776},
}

@inproceedings{yu_boosting_2024,
  author    = {Yu, Jiazuo and Zhuge, Yunzhi and Zhang, Lu and Hu, Ping and Wang, Dong and Lu, Huchuan and He, You},
  title     = {Boosting continual learning of vision-language models via mixture-of-experts adapters},
  booktitle = {Proceedings of the IEEE/CVF Conference on Computer Vision and Pattern Recognition},
  year      = {2024},
  pages     = {23219--23230},
}

@article{yu_study_2023,
  author  = {Yu, Jiya and Zhang, Jiye and Shu, Aijing and Chen, Yujie and Chen, Jianneng and Yang, Yongjie and Tang, Wei and Zhang, Yanchao},
  title   = {Study of convolutional neural network-based semantic segmentation methods on edge intelligence devices for field agricultural robot navigation line extraction},
  journal = {Computers and Electronics in Agriculture},
  year    = {2023},
  volume  = {209},
  pages   = {107811},
}

@inproceedings{zhang_abmdrnet_2021,
  author    = {Zhang, Qiang and Zhao, Shenlu and Luo, Yongjiang and Zhang, Dingwen and Huang, Nianchang and Han, Jungong},
  title     = {{ABMDRNet}: adaptive-weighted bi-directional modality difference reduction network for {RGB-T} semantic segmentation},
  booktitle = {Proceedings of the IEEE/CVF Conference on Computer Vision and Pattern Recognition},
  year      = {2021},
  pages     = {2633--2642},
}

@article{zhang_cmx_2023,
  author  = {Zhang, Jiaming and Liu, Huayao and Yang, Kailun and Hu, Xinxin and Liu, Ruiping and Stiefelhagen, Rainer},
  title   = {{CMX}: cross-modal fusion for {RGB-X} semantic segmentation with transformers},
  journal = {IEEE Transactions on Intelligent Transportation Systems},
  year    = {2023},
  volume  = {24},
  number  = {12},
  pages   = {14679--14694},
}

@inproceedings{zhang_delivering_2023,
  author    = {Zhang, Jiaming and Liu, Ruiping and Shi, Hao and Yang, Kailun and Rei{\ss}, Simon and Peng, Kunyu and Fu, Haodong and Wang, Kaiwei and Stiefelhagen, Rainer},
  title     = {Delivering arbitrary-modal semantic segmentation},
  booktitle = {Proceedings of the IEEE/CVF Conference on Computer Vision and Pattern Recognition},
  year      = {2023},
  pages     = {1136--1147},
}

@article{zhang_novel_2026,
  author  = {Zhang, Zhiwei and Zhuang, Yan and Liu, Yisha and Zhang, Xuetao},
  title   = {A novel {RGB-X} semantic segmentation network with cross-modal feature reweighting and local-global feature aggregation},
  journal = {Pattern Recognition},
  year    = {2026},
  volume  = {177},
  pages   = {113334},
}

@article{zhao_mitigating_2024,
  author  = {Zhao, Shenlu and Liu, Yichen and Jiao, Qiang and Zhang, Qiang and Han, Jungong},
  title   = {Mitigating modality discrepancies for {RGB-T} semantic segmentation},
  journal = {IEEE Transactions on Neural Networks and Learning Systems},
  year    = {2024},
  volume  = {35},
  number  = {7},
  pages   = {9380--9394},
  doi     = {10.1109/TNNLS.2022.3233089},
}

@article{zhou_mffenet_2022,
  author  = {Zhou, Wujie and Lin, Xinyang and Lei, Jingsheng and Yu, Lu and Hwang, Jenq-Neng},
  title   = {{MFFENet}: multiscale feature fusion and enhancement network for {RGB}-thermal urban road scene parsing},
  journal = {IEEE Transactions on Multimedia},
  year    = {2022},
  volume  = {24},
  pages   = {2526--2538},
}

\end{document}